\pdfoutput=1
\documentclass[letterpaper]{article}
\usepackage[preprint]{aaai2027}
\usepackage[hyphens]{url}
\usepackage{graphicx}
\usepackage{natbib}
\usepackage{caption}
\usepackage{amsmath}
\usepackage{amsfonts}
\usepackage{array}
\usepackage{booktabs}
\usepackage{multirow}
\usepackage{microtype}
\newlength{\pmwidth}
\AtBeginDocument{\settowidth{\pmwidth}{\scriptsize$\pm$0.0}}
\newcommand{\colhead}[1]{\multicolumn{1}{c}{\makebox[0pt]{#1}\hphantom{\scriptsize$\pm$0.0}}}
\newcommand{\lastcolhead}[1]{\multicolumn{1}{c@{}}{\makebox[0pt]{#1}\hphantom{\scriptsize$\pm$0.0}}}
\newcommand{\pmhead}[2]{\multicolumn{1}{c}{#2\hphantom{\scriptsize$\pm$#1}}}
\newcommand{\lastpmhead}[2]{\multicolumn{1}{c@{}}{#2\hphantom{\scriptsize$\pm$#1}}}
\title{RIVEL: Target-Rival Contrast for Open-Vocabulary\\Audio-Visual Event Localization}
\author{
    Seunggyu Jeong\textsuperscript{\rm 1,2},
    Seong-Eun Kim\textsuperscript{\rm 1,2}\corresponding
}
\affiliations{
    \textsuperscript{\rm 1}Seoul National University of Science and Technology, Seoul, Republic of Korea\\
    \textsuperscript{\rm 2}Medisensing, Seoul, Republic of Korea\\
    wa3229433@gmail.com, sekim@seoultech.ac.kr
}

\begin{document}

\maketitle

\begin{abstract}
Open-vocabulary audio-visual event localization (OV-AVEL) identifies jointly audible and visible events, including events from classes unseen during training. We present RIVEL, a target-rival localization method that compares segment-level evidence for a retrieved target with evidence from high-scoring non-target alternatives. A temporal decoder maps this comparison to a scalar target-rival contrast score $\tau$, which adjusts the target and background logits. RIVEL achieves a benchmark average (Avg) of 64.1\% on OV-AVEBench, improving on the fine-tuned ImageBind baseline reported in the original benchmark by 6.3 percentage points. Under a role-group intervention that swaps the target and rival evidence groups and their role features, the sign of $\tau$ changes from positive to negative for $76.7 \pm 4.4\%$ of all foreground segments, showing sensitivity to the assignment of target and rival roles. When retrieval is correct, the mean per-video foreground true-positive rates computed from the sign of $\tau$ are statistically equivalent for seen and unseen classes within a $\pm 2$ percentage-point margin. Our gap analysis shows that retrieval and target-conditioned localization both contribute to the seen-unseen gap. An oracle indicator of foreground presence, combined with validation-selected calibration, raises retrieval accuracy from 70.9\% to an upper bound of 89.1\%, identifying foreground-background detection as the main retrieval bottleneck. When transferred zero-shot from OV-AVEBench to AVE, RIVEL achieves $64.4 \pm 0.5\%$ accuracy.
\end{abstract}

\begin{links}
    \link{Code}{https://github.com/wa976/RIVEL}
\end{links}

\section{Introduction}
\label{sec:intro}

\begin{figure}[t]
    \centering
    \includegraphics[width=\columnwidth]{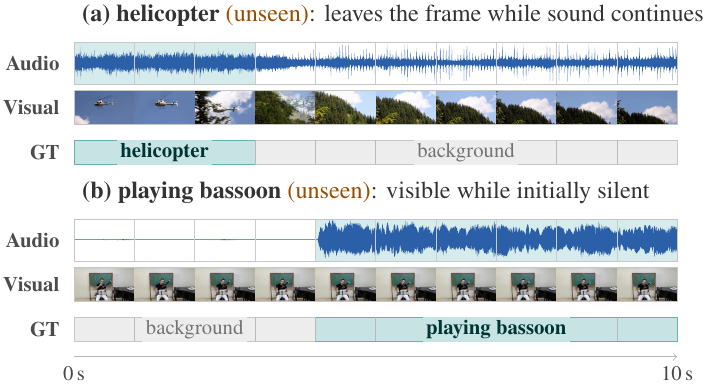}
    \caption{Two unseen-class OV-AVEL examples. Each clip has ten one-second segments, and foreground requires the same event to be audible and visible. Event identity is inferred from a vocabulary containing unseen classes. In (a), the helicopter leaves the frame while its sound continues, making later segments background despite little audio change. In (b), the player and bassoon remain visible while the bassoon is initially silent, making early segments background despite little visual change.}
    \label{fig:task}
\end{figure}

Audio-visual event localization (AVEL) identifies which event, if any, is both audible and visible in each temporal segment of a video~\citep{tian2018ave}. Segments that meet this condition are labeled foreground, and all others are labeled background. Existing closed-set methods have improved audio-visual fusion for this task~\citep{wu2019dae,xu2020cmra,zhou2021psp,xia2022cmbs,yu2022mmpyramid,xu2024cacenet}, but they assume a fixed set of event categories known during training. As a result, they generalize poorly to unseen events. Open-vocabulary AVEL (OV-AVEL)~\citep{zhou2024ovave} removes this fixed-vocabulary assumption (Figure~\ref{fig:task}). At test time, a model must identify and localize events from a candidate vocabulary that includes unseen categories. A typical OV-AVEL model performs this task by matching segment features with candidate text prototypes in a shared audio-visual-text embedding space. OV-AVEBench, built from VGGSound~\citep{chen2020vggsound}, is especially challenging because unseen categories make up the majority of its validation and test examples. A key difficulty is that the candidate vocabulary expands from the training classes to the full set of seen and unseen classes at test time. This shift can change class-normalized confidence and make fixed threshold rules sensitive to the candidate pool.

\begin{figure}[t]
    \centering
    \includegraphics[width=\columnwidth]{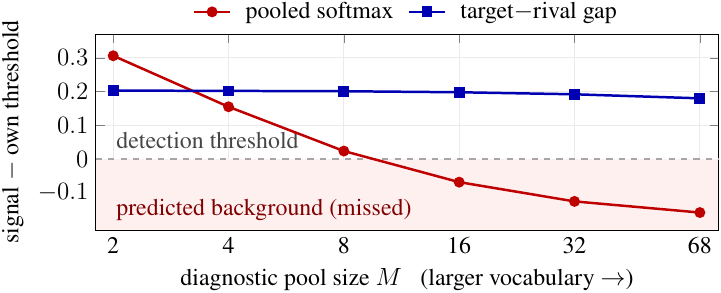}
    \caption{Controlled candidate-pool sweep, where $M$ includes event labels and background. We select a diagnostic threshold for each signal with test labels at $M{=}8$ and hold it fixed. As the pool grows to the full $M{=}68$ label space, balanced accuracy drops from 74.5\% to 50.0\% for target softmax probability and changes from 75.1\% to 74.6\% for the target-rival gap. Results are averaged over five random pools. See Appendix~\ref{app:poolinv}.}
    \label{fig:motivation}
\end{figure}

To study this effect, we consider a target probability obtained by applying softmax over the candidate pool. Since the denominator includes every candidate, this probability can fall as the pool grows even when the raw target score stays the same. Figure~\ref{fig:motivation} fixes a diagnostic threshold at $M{=}8$ as the pool grows to the full 68-label space. This isolates pool-size sensitivity rather than reproducing the 47-to-68 training-to-test shift. The softmax AUC changes only from 0.806 to 0.801, so the accuracy drop in Figure~\ref{fig:motivation} mainly reflects the fixed threshold rather than lost discrimination. RIVEL instead learns a relative signal without directly thresholding a single pool-normalized target probability.

The key localization signal is the relative evidence for the retrieved target versus its strongest alternatives. We form segment-level rival evidence from top-ranked non-target candidates, giving more weight to the candidate that best explains each segment. This focuses the decision on competitive alternatives rather than treating all candidates equally. When the pool changes, a new strong candidate can enter the rival set. Representing candidates through fixed target and rival roles avoids exposing explicit class identities to the decoder and provides the same comparison rule for seen and unseen classes. We test this cross-split consistency in \S\ref{sec:transportability}.

\textbf{RIVEL} turns this comparison into a learned localization method conditioned on video-level retrieval. A retriever selects a target class for the video. For each segment, the localizer builds rival evidence from the top non-target candidates and compares it with the target evidence over time. A temporal decoder reads target, rival, and context evidence and outputs one scalar $\tau$ per segment. We train $\tau$ to be positive for foreground and negative for background. The final readout adjusts the target and background logits in opposite directions.

Our contributions are:
\begin{enumerate}
    \item We introduce RIVEL, which localizes each segment through a temporal comparison between a retrieved target and its top-ranked non-target alternatives. RIVEL uses a single target-rival contrast score $\tau$ to adjust the target and background logits. It reaches an overall Avg of \textbf{64.1\%} on OV-AVEBench, improving on the fine-tuned ImageBind baseline reported in the original benchmark by \textbf{6.3 percentage points}. It also exceeds zero-shot audio-visual language models in overall Avg on OV-AVEBench, and reaches $64.4 \pm 0.5\%$ accuracy in cross-dataset zero-shot transfer to AVE.
    \item We test how $\tau$ responds to target-rival role assignments through a role-group intervention. Swapping target and rival evidence groups and role features changes $\tau$ from positive to negative for $76.7 \pm 4.4\%$ of all foreground segments, averaged over three seeds. This shows that $\tau$ is sensitive to how evidence is assigned to the two roles.
    \item We use oracle-target evaluation to separate the seen-unseen gap linked to target retrieval from the gap that remains in target-conditioned localization. For correctly retrieved videos, the mean per-video foreground true-positive rates computed from the sign of $\tau$ are equivalent for seen and unseen classes within a $\pm 2$ percentage-point margin under two one-sided tests (TOST). This equivalence is conditional on correct retrieval. Comparing end-to-end and oracle-target results shows that retrieval errors and the remaining localization errors both contribute to the gap.
    \item We analyze retrieval errors. An oracle indicator of foreground presence raises retrieval accuracy from 70.9\% to 88.9\%, whereas validation-selected calibration alone does not, identifying foreground-background detection as the main retrieval bottleneck.
\end{enumerate}

\section{Related Work}
\label{sec:related}

\paragraph{Audio-visual event localization.}
\citet{tian2018ave} introduced AVEL as a segment-level classification task, and later methods improved the cross-modal fusion used for this task~\citep{wu2019dae,xu2020cmra,zhou2021psp,xia2022cmbs,yu2022mmpyramid}. CACE-Net~\citep{xu2024cacenet} uses supervised contrastive learning to separate event and background features within a closed-set classifier. In RIVEL, the target-rival contrast directly determines localization. \citet{ge2023eventspecific} also condition localization on a video-level event category through event-aware branches, whereas RIVEL compares the retrieved target with high-scoring rivals through role-based inputs that also apply to unseen classes. Related tasks include sound source localization~\citep{hu2022mix,senocak2018learning}, audio-visual video parsing~\citep{tian2020unified,wu2021explore}, and audio-visual segmentation~\citep{zhou2022avs}. These tasks are usually evaluated with a fixed vocabulary. \citet{zhou2024ovave} introduced OV-AVEL and OV-AVEBench and evaluated ImageBind-based baselines~\citep{girdhar2023imagebind}. We follow their benchmark protocol and scoring pipeline but learn a target-rival localization rule. Two closely related methods study open-vocabulary audio-visual event perception. AV$^2$A~\citep{shaar2025av2a} uses training-free score fusion and dynamic thresholds, while OV-DAVEL~\citep{yu2025ovdavel} addresses dense localization in untrimmed videos on UnAV-100~\citep{geng2023unav}. RIVEL instead focuses on target-conditioned localization under the OV-AVEBench protocol.

\paragraph{Open-vocabulary recognition.}
Open-vocabulary recognition matches input features with text embeddings in a shared space, allowing models to recognize categories that were not used for task-specific training~\citep{radford2021clip}. This approach has been widely studied in object detection~\citep{zareian2021ovd,gu2022openvocab,minderer2022simple} and action recognition~\citep{ni2022expanding,wang2021actionclip,ju2022prompting}. OV-AVEL extends it to a shared audio-visual-text space and also requires temporal localization. Zero-shot temporal action detection is a related setting. STALE~\citep{stale2022} aligns visual snippets with text embeddings and predicts class scores and a foreground mask in parallel. It uses only visual input, whereas OV-AVEL requires the audio and visual streams to contain the same event. RIVEL uses a target-rival contrast score to decide whether the retrieved event is present in each segment.

\paragraph{Target-rival decision rules and generalization.}
A central question in open-vocabulary learning is whether a rule learned from seen classes also works for unseen classes. We evaluate this cross-split consistency through the foreground true-positive rate based on the sign of $\tau$ (\S\ref{sec:transportability}). RIVEL forms this decision by comparing the target with high-scoring non-target alternatives. This resembles hard-negative mining in metric learning~\citep{schroff2015facenet} and the use of negative samples in contrastive learning~\citep{oord2018cpc}.

\begin{figure*}[t]
    \centering
    \includegraphics[width=\textwidth]{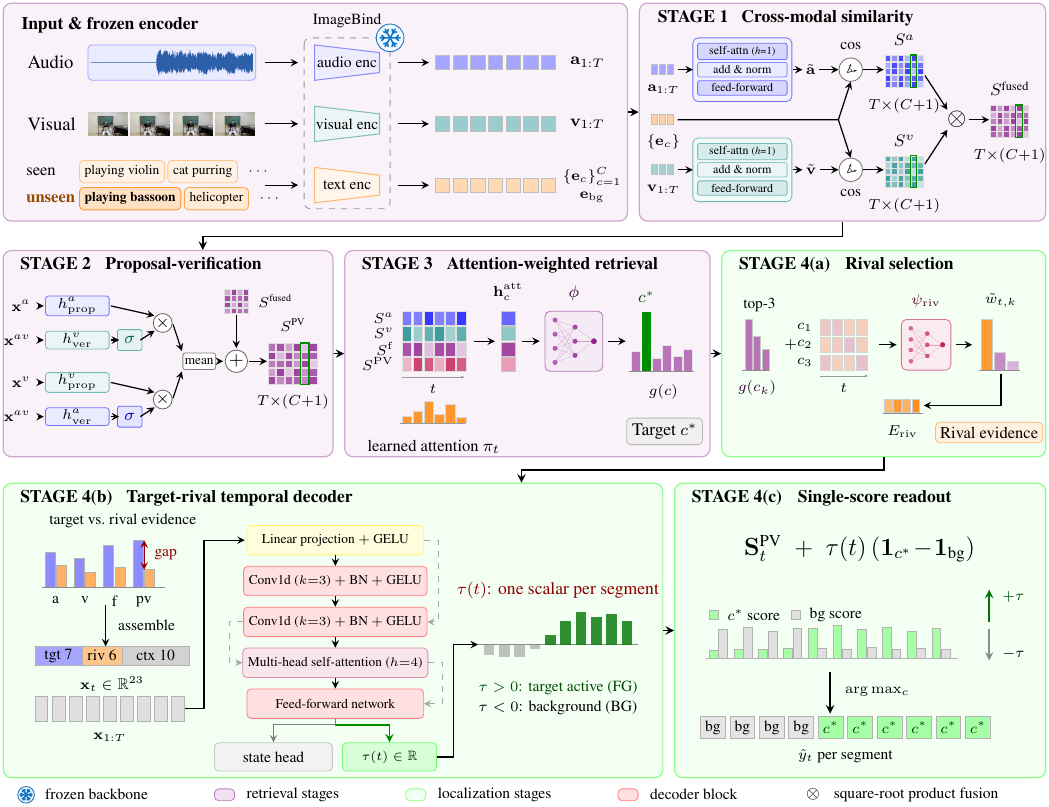}
    \caption{Overview of RIVEL using the ``playing bassoon'' example from Figure~\ref{fig:task}. Stage 1 computes segment-level similarity scores from frozen ImageBind features, and Stage 2 converts them into PV logits. Stage 3 retrieves the video-level target $c^*$. Stage 4 forms rival evidence from the top-$K$ non-target candidates and compares it with target evidence over time. The decoder produces one target-rival contrast score $\tau(t)$ per segment, which adjusts the target and background logits. In the diagram, tgt, riv, and ctx denote target, rival, and context; a, v, f, and PV denote audio, visual, fused, and proposal-verification.}
    \label{fig:overview}
\end{figure*}

\section{Method}
\label{sec:method}

\subsection{Problem Formulation}

A video is divided into $T$ segments. Let $\mathbf{a}_t \in \mathbb{R}^d$ and $\mathbf{v}_t \in \mathbb{R}^d$ denote the audio and visual features of segment $t$ extracted from a frozen ImageBind backbone~\citep{girdhar2023imagebind}. Let $\{\mathbf{e}_c\}_{c=1}^C$ be the text prototypes of the $C$ candidate event classes. Following \citet{zhou2024ovave}, we also use a background prototype $\mathbf{e}_{\text{bg}}$ obtained using the special text prompt ``other.'' Together, the event classes and background form $C+1$ candidate labels.

The task is to assign each segment a label $y_t \in \{1,\ldots,C,\text{bg}\}$. A segment receives the background label when no candidate event is annotated as being both audible and visible in that segment. For each segment, the model produces logits $\boldsymbol{\ell}_t \in \mathbb{R}^{C+1}$ over the $C$ event classes and background. The predicted label is
\begin{equation}
    \hat{y}_t
    = \operatorname*{arg\,max}_{c \in \{1,\ldots,C,\mathrm{bg}\}}
    \ell_{t,c}.
    \label{eq:prediction}
\end{equation}
The training vocabulary contains only seen classes, while the test vocabulary contains both seen and unseen classes. The model must therefore identify and localize unseen events without training examples from those classes.

\subsection{Target-Rival Formulation}

An absolute localization rule can threshold a target probability computed by a softmax over the full candidate vocabulary. As discussed in \S\ref{sec:intro}, this probability depends on the candidate pool. RIVEL instead compares the retrieved target with high-scoring non-target alternatives. The final foreground decision is not obtained by thresholding a single pool-normalized target probability, and the top-$K$ construction focuses the decoder on competitive alternatives.

Let $c^*$ denote the retrieved target label. For each segment $t$, let $\mathbf{E}_{\mathrm{tgt}}(t)$ denote the target evidence. We form the rival evidence $\mathbf{E}_{\mathrm{riv}}(t)$ as a weighted summary of the top-$K$ non-target candidates, assigning more weight to stronger rivals at that segment. Let $\mathbf{Z}(t)$ denote a context-feature vector comprising retrieval and cross-modal information. A temporal decoder $f_\theta$ reads the whole sequence of segment inputs, and a learned scalar $\gamma$ scales its output at segment $t$:
\begin{equation}
\begin{aligned}
    \mathbf{x}_t
    &=
    \left[
    \mathbf{E}_{\mathrm{tgt}}(t);
    \mathbf{E}_{\mathrm{riv}}(t);
    \mathbf{Z}(t)
    \right],\\
    \tau(t)
    &=
    \gamma\left[f_\theta(\mathbf{x}_{1:T})\right]_t.
\end{aligned}
    \label{eq:tau}
\end{equation}
The decoder is trained so that $\tau(t)>0$ indicates that the retrieved target $c^*$ is active in segment $t$, while $\tau(t)<0$ indicates background.

Representing candidates through target and rival roles rather than fixed class identities allows the same decoder to be applied to unseen classes. A newly added candidate affects the explicit rival evidence when it becomes a top-ranked alternative. We examine whether the foreground response based on the sign of $\tau$ is consistent across seen and unseen classes in \S\ref{sec:transportability}.

\subsection{Architecture}

RIVEL consists of four stages (Figure~\ref{fig:overview}). Stage 1 computes segment-level similarity scores, Stage 2 produces PV logits, Stage 3 retrieves a video-level target $c^*$, and Stage 4 compares the target with non-target rivals over time. The resulting target-rival contrast score adjusts the target and background logits before the final class prediction. The retrieved target conditions this adjustment but does not restrict the final label space.

\paragraph{Stage 1: Cross-modal similarity.} Separate temporal adapters refine the frozen audio and visual features $\mathbf{a}_t$ and $\mathbf{v}_t$ into $\tilde{\mathbf{a}}_t$ and $\tilde{\mathbf{v}}_t$. Each adapter applies one self-attention block across the $T$ segments. The audio and visual streams do not attend to one another at this stage. We then compute audio-text and visual-text cosine similarities for every candidate label. Following the released implementation of \citet{zhou2024ovave}, we use square-root product fusion:
\begin{equation}
    \bar{S}^{\text{fused}}_{t,c}
    =
    \sqrt{
    \operatorname{ReLU}
    \left(S^a_{t,c}S^v_{t,c}\right)
    }.
    \label{eq:fusion}
\end{equation}
Here $S^a_{t,c}=\cos(\tilde{\mathbf{a}}_t,\mathbf{e}_c)$ and $S^v_{t,c}=\cos(\tilde{\mathbf{v}}_t,\mathbf{e}_c)$. Applying ReLU to the product sets the fused score to zero whenever the audio-text and visual-text similarities have opposite signs. Although the absence of modality-wise rectification in Eq.~\ref{eq:fusion} allows two negative similarity values to yield a positive score, such pairs are ranked first in at most 4 out of $58{,}200$ test segments per seed. We then min-max normalize $\bar{\mathbf{S}}^{\text{fused}}_t$ across the $C+1$ candidate labels within each segment, with $10^{-8}$ added to the denominator, to obtain $\mathbf{S}^{\text{fused}}_t\in\mathbb{R}^{C+1}$.

\paragraph{Stage 2: Proposal-verification (PV).} Stage 2 refines each fused score into an unnormalized PV logit through two cross-modal updates. The audio and visual proposal heads produce scalar scores $p^a_{t,c}$ and $p^v_{t,c}$. Two verification heads read the paired audio-visual evidence and produce gates $q^a_{t,c}$ and $q^v_{t,c}$:
\begin{equation}
\begin{aligned}
    p^m_{t,c}
    &=
    h^m_{\mathrm{prop}}(\mathbf{x}^m_{t,c}),
    \quad m\in\{a,v\}, \\
    q^m_{t,c}
    &=
    \sigma\!\left(
    h^m_{\mathrm{ver}}(\mathbf{x}^{av}_{t,c})
    \right),
    \quad m\in\{a,v\}, \\
    S^{\mathrm{PV}}_{t,c}
    &=
    S^{\mathrm{fused}}_{t,c}
    +
    \tfrac{1}{2}
    \left(
    p^a_{t,c}q^v_{t,c}
    +
    p^v_{t,c}q^a_{t,c}
    \right).
\end{aligned}
\label{eq:pv}
\end{equation}
Here $\mathbf{x}^m_{t,c}$ contains modality-specific class evidence, while $\mathbf{x}^{av}_{t,c}$ contains paired audio-visual scores and agreement features. Each verification value lies in $[0,1]$ and therefore acts as a soft gate on the corresponding proposal score. Appendix~\ref{app:impl} lists the inputs and their dimensions.

\paragraph{Stage 3: Attention-weighted retrieval.} Stage 3 retrieves a video-level target from the full label space. For each candidate label $c\in\{1,\ldots,C,\mathrm{bg}\}$, we collect its four segment-level scores as $\mathbf{s}_{t,c}=[S^a_{t,c},S^v_{t,c},S^{\mathrm{fused}}_{t,c},S^{\mathrm{PV}}_{t,c}]$.
\begin{equation}
\begin{aligned}
    \pi_{t,c}
    &=
    \operatorname{softmax}_{t}
    \left(\psi(\mathbf{u}_{t,c})\right), \\[2pt]
    \mathbf{h}^{\mathrm{att}}_c
    &=
    \sum_{t=1}^{T}
    \pi_{t,c}\mathbf{s}_{t,c}, \\[2pt]
    g(c)
    &=
    \lambda h_c^{\mathrm{att,PV}}
    +
    \phi\!\left(
    \left[
    \mathbf{h}^{\mathrm{att}}_c,
    \mathbf{h}^{\mathrm{mean}}_c,
    \mathbf{h}^{\mathrm{max}}_c
    \right]
    \right).
\end{aligned}
\label{eq:retriever}
\end{equation}
The retrieval score combines temporal attention with pooled statistics. Here $\mathbf{u}_{t,c}=[\mathbf{s}_{t,c},|S^a_{t,c}-S^v_{t,c}|]$ is the attention input, $\mathbf{h}^{\mathrm{mean}}_c=\operatorname{mean}_t\mathbf{s}_{t,c}$, and $\mathbf{h}^{\mathrm{max}}_c=\operatorname{max}_t\mathbf{s}_{t,c}$. The network $\psi$ computes temporal attention weights, whereas $\phi$ maps the pooled statistics to the candidate score, and $\lambda$ is a learned scale. The component $h_c^{\mathrm{att,PV}}$ is the attention-pooled PV logit. At test time, the target is $c^*=\operatorname*{arg\,max}_c g(c)$ and may be an event class or background. During training, the retriever is supervised with the ground-truth video label, while the ground-truth target label is used to condition Stage 4.

\paragraph{Stage 4: Target-rival temporal localization.} Stage 4 is conditioned on the retrieved target $c^*$. It forms segment-level rival evidence from high-scoring non-target candidates and compares it with the target evidence over the full sequence. The resulting target-rival contrast score $\tau(t)$ adjusts the target and background logits. This stage has three components.

\textit{(i) Rival selection.} We first select the top-$K$ non-target candidates according to the video-level retrieval scores, with $K=3$. When $c^*$ is an event class, background can be selected as a rival if it is highly ranked. Conversely, if $c^*=\mathrm{bg}$, all rivals are event labels. The attention head uses both the retrieval prior and audio-visual evidence to assign segment-specific weights.
\begin{equation}
\begin{aligned}
    \tilde{\mathbf{w}}_t
    &=
    \eta\mathbf{w}^{\mathrm{st}}_t
    +
    (1-\eta)\mathbf{w}^{\mathrm{soft}}_t, \\
    \mathbf{E}_{\mathrm{riv}}(t)
    &=
    \sum_{k=1}^{K}
    \tilde{w}_{t,k}\mathbf{E}_{c_k}(t).
\end{aligned}
\label{eq:rival}
\end{equation}
Here $\mathbf{w}^{\mathrm{soft}}_t$ is a soft weight vector, $\mathbf{w}^{\mathrm{st}}_t$ is a straight-through one-hot vector, and $\eta\in[0,1]$ controls their mixture. The candidate $c_k$ is the $k$-th non-target candidate, and $\mathbf{E}_{c_k}(t)$ is its segment-level evidence. The one-hot vector selects a single rival in the forward pass, while gradients are propagated through the corresponding soft weights.

\textit{(ii) Temporal decoding.} The decoder input $\mathbf{x}_t\in\mathbb{R}^{23}$ in Eq.~\ref{eq:tau} is built for each segment. The target, rival, and context groups contain 7, 6, and 10 features, respectively. Table~\ref{tab:decoder_features} lists their contents. This organization assigns fixed semantic roles to the input groups. Because the rival group includes the rival-minus-target PV difference, the target and rival groups overlap by construction.

\begin{table}[t]
    \centering
    \small
    \setlength{\tabcolsep}{2.5pt}
    \begin{tabular}{@{}lp{5.45cm}c@{}}
        \toprule
        Group & Feature & Dim. \\
        \midrule
        \multirow{2}{*}{Target}
          & audio, visual, and fused target scores; PV target logit & 4 \\
          & audio, visual, and fused target probabilities & 3 \\
        \midrule
        \multirow{3}{*}{Rival}
          & attention-weighted audio, visual, and fused scores; PV logit & 4 \\
          & attention-weighted fused probability & 1 \\
          & rival-minus-target PV difference & 1 \\
        \midrule
        \multirow{4}{*}{Context}
          & cross-modal agreement and fused margin & 2 \\
          & target and rival membership indicators & 4 \\
          & retrieval confidence and margin & 2 \\
          & rival confidence and selection entropy & 2 \\
        \bottomrule
    \end{tabular}
    \caption{Composition of the decoder input $\mathbf{x}_t$.}
    \label{tab:decoder_features}
\end{table}

The decoder processes the sequence $\{\mathbf{x}_t\}_{t=1}^{T}$ rather than treating each segment independently. After a linear projection, two one-dimensional convolutions with kernel size 3, batch normalization, and GELU form a residual branch that is added to the projected input. Four-head self-attention and a feed-forward block then capture longer temporal context. A linear head produces one raw score for each segment, and the learned scale $\gamma$ converts it to $\tau(t)$ as in Eq.~\ref{eq:tau}. An auxiliary head predicts a three-way state during training but does not enter the final prediction. We examine the role of temporal reasoning in \S\ref{sec:margin}.

\textit{(iii) Single-score readout.}
The decoder score modifies only the target and background logits as follows.
\begin{equation}
    \boldsymbol{\ell}_t
    =
    \mathbf{S}^{\mathrm{PV}}_t
    +
    \tau(t)
    \left(
    \mathbf{1}_{c^*}
    -
    \mathbf{1}_{\mathrm{bg}}
    \right),
    \label{eq:localization}
\end{equation}
where $\mathbf{S}^{\mathrm{PV}}_t$ denotes the unnormalized PV logits over the event classes and background. A positive $\tau(t)$ increases the target logit and decreases the background logit by the same amount. A negative value reverses this update. If $c^*=\mathrm{bg}$, the two indicator vectors cancel and Stage 4 leaves the PV logits unchanged. The logits of all other event classes remain unchanged, and the final prediction is made over the full label space using Eq.~\ref{eq:prediction}.

\subsection{Training}
\label{sec:training}

\paragraph{Oracle target during training.}
During training, we provide the ground-truth video class to Stage 4, while the retriever is trained to predict it. This oracle target class determines rival selection, the decoder input, and the final readout, allowing the localizer to learn from correct target-rival pairs. At test time, Stage 4 uses the target $c^*$ predicted by the retriever. All main results use predicted targets and therefore include retrieval errors. We use oracle target classes only for the analyses in \S\ref{sec:transportability} and \S\ref{sec:closing_gap}. The difference between training and inference is discussed as a limitation in \S\ref{sec:conclusion}.

\paragraph{Training objective.}
We minimize
\begin{equation}
    \mathcal{L}
    =
    \mathcal{L}_{\mathrm{final}}
    +0.5\,\mathcal{L}_{\mathrm{PV}}
    +\mathcal{L}_{\mathrm{ret}}
    +0.5\,\mathcal{L}_{\mathrm{state}}
    +0.5\,\mathcal{L}_{\mathrm{TR}}.
    \label{eq:objective}
\end{equation}
The final, PV, and retrieval terms are cross-entropy losses on $\boldsymbol{\ell}_t$, $\mathbf{S}^{\mathrm{PV}}_t$, and $g(c)$, and only $\mathcal{L}_{\mathrm{ret}}$ supervises the retriever directly. The score $\tau$ is trained through $\mathcal{L}_{\mathrm{final}}$ and $\mathcal{L}_{\mathrm{TR}}$, a binary cross-entropy with foreground segments as positives, and $\mathcal{L}_{\mathrm{state}}$ is a KL loss on the auxiliary state head (Appendix~\ref{app:impl}).

\section{Experiments}
\label{sec:experiments}

\subsection{Setup}

OV-AVEBench~\citep{zhou2024ovave} is an open-vocabulary AVEL benchmark built from VGGSound~\citep{chen2020vggsound}. It contains $24{,}800$ ten-second videos from 67 classes, including 46 seen and 21 unseen classes. Each video is divided into 10 one-second segments. The dataset contains $13{,}182$ training, $5{,}798$ validation, and $5{,}820$ test videos. The training split contains only seen classes. Approximately 30\% and 70\% of validation/test videos belong to seen and unseen classes, respectively. Following the benchmark, Table~\ref{tab:main_results} assigns each background-only video to the seen or unseen subset of its source class. Our other analyses compare seen and unseen event videos (1,246 and 3,168 test videos) and treat the 1,406 background-only videos separately. We select checkpoints using validation Avg and report the final results on the test set. We report segment accuracy (Acc), segment-level F1 (Seg-F1), and event-level F1 (Eve-F1), and define $\mathrm{Avg}=(\mathrm{Acc}+\mathrm{Seg\text{-}F1}+\mathrm{Eve\text{-}F1})/3$. Results are averaged over seeds 123, 456, and 789. For RIVEL, Table~\ref{tab:main_results} reports the mean and standard deviation of each metric over the three seeds.

ImageBind-Huge~\citep{girdhar2023imagebind} provides frozen 1024-dimensional audio, visual, and text features. We train the remaining modules for 10 epochs with Adam, a constant learning rate of $5\times10^{-5}$, and batch size 32. Excluding the frozen backbone, RIVEL contains $4.52$M trainable parameters. Appendix~\ref{app:impl} gives further optimization, architecture, and environment details.

\subsection{Main Results}

\begin{table*}[t]
    \centering
    \small
    \setlength{\tabcolsep}{2.5pt}
    \begin{tabular}{@{}p{2.35cm}*{12}{c<{\hspace{\pmwidth}}}@{}}
        \toprule
        & \multicolumn{4}{c}{Seen} & \multicolumn{4}{c}{Unseen} & \multicolumn{4}{c}{Total} \\
        \cmidrule(lr){2-5} \cmidrule(lr){6-9} \cmidrule(lr){10-13}
        Method & \colhead{Acc} & \colhead{Seg-F1} & \colhead{Eve-F1} & \colhead{Avg} & \colhead{Acc} & \colhead{Seg-F1} & \colhead{Eve-F1} & \colhead{Avg} & \colhead{Acc} & \colhead{Seg-F1} & \colhead{Eve-F1} & \lastcolhead{Avg} \\
        \midrule
        \multicolumn{13}{@{}l}{\textit{Training-free}} \\
        Video-LLaMA2 & 50.1 & 40.6 & 32.0 & 40.9 & 48.5 & 38.5 & 29.0 & 38.6 & 48.9 & 39.1 & 29.8 & 39.3 \\
        Qwen3-Omni$^\dagger$ & 56.3 & 49.9 & 47.0 & 51.0 & 61.5 & 54.1 & 50.6 & 55.4 & 60.0 & 52.9 & 49.5 & 54.1 \\
        Gemini 3 Flash$^\dagger$ & 60.7 & 54.7 & 52.0 & 55.8 & \textbf{67.4} & \textbf{60.1} & \textbf{56.8} & \textbf{61.5} & 65.5 & \underline{58.6} & \underline{55.4} & \underline{59.8} \\
        CLIP\&CLAP & 51.4 & 41.4 & 31.9 & 41.6 & 51.6 & 42.2 & 31.6 & 41.8 & 51.5 & 41.9 & 31.7 & 41.7 \\
        ImageBind (TF) & 57.5 & 45.0 & 34.0 & 45.5 & 59.8 & 47.3 & 34.0 & 47.0 & 59.2 & 46.7 & 34.0 & 46.6 \\
        AV$^2$A$^\dagger$ & 48.7 & 43.4 & 40.6 & 44.3 & 54.0 & 47.0 & 43.0 & 48.0 & 52.5 & 46.0 & 42.3 & 46.9 \\
        AV$^2$A (IB)$^\dagger$ & 56.3 & 50.0 & 47.1 & 51.1 & 62.4 & 54.5 & 50.2 & 55.7 & 60.7 & 53.2 & 49.3 & 54.4 \\
        \midrule
        \multicolumn{13}{@{}l}{\textit{Fine-tuning}} \\
        CMRA & 65.2 & 58.8 & 54.3 & 59.4 & 36.0 & 31.0 & 26.3 & 31.1 & 44.3 & 38.9 & 34.3 & 39.2 \\
        AVEL & \underline{76.6} & 63.6 & 56.0 & 65.4 & 44.6 & 33.2 & 24.0 & 34.0 & 53.8 & 41.9 & 33.2 & 42.9 \\
        PSP & 75.4 & 66.8 & 61.0 & 67.7 & 33.7 & 28.2 & 24.2 & 28.7 & 45.6 & 39.3 & 34.7 & 39.9 \\
        MM-Pyramid & 76.5 & \underline{66.9} & \underline{62.3} & \underline{68.6} & 36.8 & 29.0 & 23.8 & 29.9 & 48.4 & 40.2 & 35.2 & 41.2 \\
        ImageBind (FT) & 72.5 & 61.8 & 54.5 & 62.9 & 64.9 & 55.0 & 47.5 & 55.8 & \underline{67.1} & 56.9 & 49.5 & 57.8 \\
        \midrule
        \textbf{RIVEL (ours)} & \textbf{77.9}\rlap{\scriptsize$\pm$0.3} & \textbf{71.8}\rlap{\scriptsize$\pm$0.1} & \textbf{69.3}\rlap{\scriptsize$\pm$0.1} & \textbf{73.0}\rlap{\scriptsize$\pm$0.2} & \underline{66.4}\rlap{\scriptsize$\pm$0.8} & \underline{59.6}\rlap{\scriptsize$\pm$0.7} & \underline{55.5}\rlap{\scriptsize$\pm$0.8} & \underline{60.5}\rlap{\scriptsize$\pm$0.8} & \textbf{69.7}\rlap{\scriptsize$\pm$0.5} & \textbf{63.1}\rlap{\scriptsize$\pm$0.5} & \textbf{59.5}\rlap{\scriptsize$\pm$0.6} & \textbf{64.1}\rlap{\scriptsize$\pm$0.5} \\
        \bottomrule
    \end{tabular}
    \caption{Results on the OV-AVEBench test set. All metric values are percentages. The best value in each column is in bold, and the second best is underlined. Seen and Unseen follow the benchmark split, which includes background-only videos. Baseline values are taken from \citet{zhou2024ovave}. Rows marked $\dagger$ are our own runs, evaluated with the same code as RIVEL. AV$^2$A uses its official CLIP\&CLAP code, and AV$^2$A (IB) uses ImageBind features with validation-selected thresholds. RIVEL results are reported as mean $\pm$ standard deviation over three seeds. Method references are given in the text.}
    \label{tab:main_results}
\end{table*}

\citet{zhou2024ovave} introduced OV-AVEL and reported training-free and fine-tuned ImageBind baselines, including comparisons with Video-LLaMA2 and CLIP\&CLAP~\citep{videollama2,radford2021clip,clap2023}. We also compare RIVEL with representative closed-set AVEL methods~\citep{tian2018ave,xu2020cmra,zhou2021psp,yu2022mmpyramid}. RIVEL improves the overall Avg over the fine-tuned ImageBind baseline from 57.8 to 64.1, a gain of 6.3 percentage points (Table~\ref{tab:main_results}). The closed-set methods perform much better on seen classes than on unseen classes, reflecting their reliance on seen training labels. RIVEL obtains an Avg of 73.0 on seen classes and 60.5 on unseen classes. Eve-F1 rises by 10.0 points over the same baseline, from 49.5 to 59.5, so the gain also holds at the event level.

Following the benchmark's Video-LLaMA2 protocol, we also evaluate Gemini 3 Flash~\citep{google2025gemini3flash} and Qwen3-Omni~\citep{xu2025qwen3omni} in a zero-shot setting using ten video frames, the audio track, and 67 class names with an additional ``none'' option. RIVEL outperforms both models and AV$^2$A~\citep{shaar2025av2a} in overall Avg. While the audio-visual language models have an advantage on unseen-class event videos, particularly for events spanning the entire clip, RIVEL is stronger on background-only videos and events lasting six seconds or less. Appendix~\ref{app:mllm} provides the evaluation protocol, per-subset results, and runtime comparisons.

\subsection{Component Ablation}

\begin{table}[t]
    \centering
    \small
    \begin{tabular}{@{}lc<{\hspace{\pmwidth}}@{}}
        \toprule
        Configuration & \lastcolhead{Avg} \\
        \midrule
        Cross-modal similarity (Stage 1) & 57.0\rlap{\scriptsize$\pm$1.0} \\
        \;+ Proposal-verification (Stage 2) & 58.4\rlap{\scriptsize$\pm$0.2} \\
        \;+ Attention-weighted retrieval (Stage 3) & 61.4\rlap{\scriptsize$\pm$0.8} \\
        \;+ Target-rival temporal localization (Stage 4) & \textbf{64.1}\rlap{\scriptsize$\pm$0.5} \\
        \bottomrule
    \end{tabular}
    \caption{Cumulative component ablation on OV-AVEBench. Each row retrains the listed stages and reports the test Avg (\%) as mean $\pm$ standard deviation over three seeds. Stage 3 predicts only between the retrieved target and background using their PV logits. Stage 4 is kept as one block because rival selection alone has no localization output.}
    \label{tab:component_ablation}
\end{table}

Stage 2 raises Avg from 57.0 to 58.4 (Table~\ref{tab:component_ablation}). Stages 3 and 4 add 3.0 and 2.7 points via retrieval and target-rival localization, respectively. Retraining each row means the Stage 3--4 gains include inter-stage interactions rather than isolated effects. The Stage 3 row predicts only between $c^*$ and background. With full-label prediction, as in Stage 4, it reaches 57.6.

Appendix~\ref{app:decoder_ablation} ablates the decoder evidence groups. Because the groups overlap, rival $+$ context comes within 0.13 points of the full input, and the ablation does not isolate independent contributions. Figure~\ref{fig:progression} visualizes the stage progression.

\subsection{Cross-Dataset Transfer to AVE}
\label{sec:ave}

AVE~\citep{tian2018ave} is a closed-set benchmark with 28 classes. Without AVE training data, RIVEL trained on OV-AVEBench achieves $64.4 \pm 0.5\%$ accuracy on AVE, compared with 61.9\% for the fine-tuned ImageBind baseline. Accuracy is highest on AVE classes absent from OV-AVEBench (67.0\%), so the transfer does not depend on class overlap. On the same ImageBind features, AV$^2$A reaches 72.4\% with thresholds tuned on LLP but 57.7\% when tuned only on OV-AVEBench. Part of the gap to the LLP-tuned AV$^2$A comes from the background prior that RIVEL learns on OV-AVEBench. Every AVE video contains an event, yet RIVEL retrieves background for 25\% of them, and excluding background from retrieval raises its accuracy to 72.2\%. The comparison therefore depends on the tuning data, and AVE's closed vocabulary does not test candidate expansion (Appendix~\ref{app:ave}).

\section{Analysis}
\label{sec:analysis}

\subsection{Sensitivity to Target-Rival Role Assignment}
\label{sec:intervention}

We test whether $\tau$ responds to the assignment of target and rival roles rather than tracking the original target evidence regardless of role. On the test set, we swap the target and rival evidence groups and their role features while holding retrieval confidence, retrieval margin, rival confidence, selection entropy, and rival weights fixed. If $\tau$ uses the assigned roles, this intervention should reverse the sign of $\tau$ on foreground segments. The sign changes from positive to negative for $76.7 \pm 4.4\%$ of all foreground segments, averaged over three seeds.

Swapping all but the difference feature still reverses $\tau$ for $45.2 \pm 16.8\%$ of foreground segments, whereas negating only that feature reverses $1.6 \pm 1.2\%$. Under the full swap, the final label changes for $64.3 \pm 7.7\%$ of these segments (Appendix~\ref{app:decoder_ablation}). Thus $\tau$ depends on how evidence is assigned to the target and rival roles, not only on the difference feature, although the partial sign reversal also indicates that fixed context features affect the decoder output.

\subsection{Seen-Unseen Generalization under Correct Retrieval}
\label{sec:transportability}

\begin{figure}[t]
    \centering
    \includegraphics[width=\columnwidth]{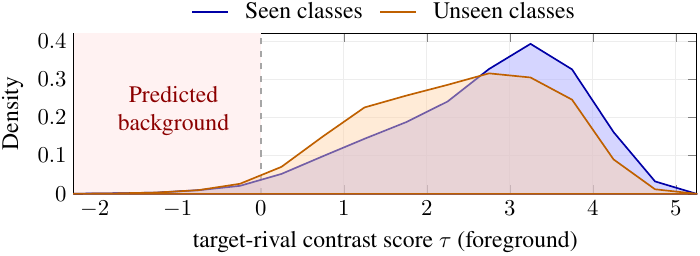}
    \caption{Target-rival contrast scores on foreground segments of correctly retrieved videos, pooled over three seeds. The seen and unseen distributions overlap, and about $98\%$ of foreground segments have $\tau>0$ in both splits. A video-level TOST finds equivalence within a $\pm 2$ percentage-point margin. Per-seed statistics are provided in Appendix~\ref{app:tost}.}
    \label{fig:transportability}
\end{figure}

For correct retrievals, foreground-segment $\tau$ distributions are similar across seen and unseen classes (Figure~\ref{fig:transportability}), with means of 2.68 and 2.35 (Cohen's $d=0.29$). About $98\%$ of foreground segments have $\tau>0$ in both splits. A video-level TOST finds their foreground true-positive rates (FG-TPRs) equivalent within $\pm 2$ percentage points in every seed. This margin is smaller than the 4.3-point oracle-target reduction in the seen-unseen gap and the 11.7-point end-to-end gap. Equivalence also holds at $\pm 3$ and $\pm 5$ points in every seed and at $\pm 1$ point in two seeds. These exploratory tests are not corrected for multiple comparisons. Because these videos are correctly retrieved, $c^*$ is always an event class, and the sign of $\tau$ agrees with the final prediction on 94.7\% of their foreground segments.

The equivalence is conditional on correct retrieval. Over all event videos, the final-prediction FG-TPR is 78.0\% for seen and 67.8\% for unseen classes, mainly because retrieval fails for 17\% and 27\% of them. Sign-based accuracy under correct retrieval still differs by 2.3 points because it also scores background segments (Appendix~\ref{app:tost}).

Equivalent FG-TPRs do not remove the 11.7-point end-to-end Avg gap (73.7 versus 62.0 on seen and unseen event videos). Oracle target classes reduce it to $7.4 \pm 0.6$ points, closing 4.3 points, with residual Seg-F1 and Eve-F1 gaps of 7.2 and 9.1 points. Thus, target-conditioned localization also differs after correct target selection. \S\ref{sec:closing_gap} examines calibration, and Appendix~\ref{app:unav100} reports UnAV-100 results over ten class splits at two seen-unseen ratios.

\subsection{Role of Temporal Modeling}
\label{sec:margin}

Using the scaled target-minus-rival PV logit gap as $\tau$ gives $57.7 \pm 0.5$ Avg, and a segment-wise linear head on the same decoder input gives $58.7 \pm 1.2$, while RIVEL's temporal decoder reaches $64.1 \pm 0.5$. On unseen event videos, the gap readout reaches 49.9 versus 62.0 for RIVEL. These baselines differ from RIVEL in both nonlinear capacity and temporal processing. A nonlinear segment-wise control with the same decoder layers and width but no cross-segment interaction reaches $62.8 \pm 0.9$, and RIVEL exceeds it in all three seeds by $1.3 \pm 0.4$ points. Most of the gain over the linear head thus comes from nonlinear capacity, and temporal interactions add a smaller but consistent improvement.

\subsection{Retrieval Error Analysis}
\label{sec:closing_gap}

Retrieval must identify the event class and whether the video contains any foreground event. RIVEL reaches 84.7 Avg on the 70.9\% of test videos with correct retrieval and 13.9 on the others. For 13\% of event videos the retriever selects background, the Stage 4 update cancels in Eq.~\ref{eq:localization}, and RIVEL scores 17.1, versus 56.5 with the oracle target (Appendix~\ref{app:retrieval}).

Table~\ref{tab:decomp} separates the two decisions. An oracle foreground-presence indicator raises retrieval accuracy from 70.9 to 88.9. Per-class calibration~\citep{zhou2023distnorm} alone leaves it at 70.7, trading background accuracy (54.6 to 33.0) for event-class accuracy. Together they reach an oracle upper bound of 89.1, so class selection is less limiting once foreground presence is known.

\begin{table}[t]
    \centering
    \small
    \setlength{\tabcolsep}{4pt}
    \begin{tabular}{@{}l*{4}{r<{\hspace{\pmwidth}}}@{}}
        \toprule
        Setting & \colhead{Total} & \colhead{Seen} & \colhead{Unseen} & \lastcolhead{BG} \\
        \midrule
        Raw & 70.9\rlap{\scriptsize$\pm$1.4} & 82.9\rlap{\scriptsize$\pm$1.0} & 73.5\rlap{\scriptsize$\pm$4.4} & 54.6\rlap{\scriptsize$\pm$5.4} \\
        Calibration only & 70.7\rlap{\scriptsize$\pm$0.7} & 86.8\rlap{\scriptsize$\pm$0.4} & 81.1\rlap{\scriptsize$\pm$2.7} & 33.0\rlap{\scriptsize$\pm$3.4} \\
        \midrule
        Oracle FG/BG only & 88.9\rlap{\scriptsize$\pm$1.2} & 89.1\rlap{\scriptsize$\pm$0.2} & 83.9\rlap{\scriptsize$\pm$2.1} & 100.0 \\
        Oracle FG/BG $+$ cal. & 89.1\rlap{\scriptsize$\pm$1.0} & 89.0\rlap{\scriptsize$\pm$0.3} & 84.3\rlap{\scriptsize$\pm$1.8} & 100.0 \\
        \bottomrule
    \end{tabular}
    \caption{Retrieval accuracy (\%) on OV-AVEBench, reported as mean $\pm$ standard deviation over three seeds. The two oracle rows use ground-truth foreground presence and are upper bounds, not realizable results. Calibration uses validation-selected class-score correction (Appendix~\ref{app:retrieval}). BG denotes background-only videos.}
    \label{tab:decomp}
\end{table}

Without the oracle, calibration raises Avg on unseen event videos from 62.0 to 66.0 but adds false alarms on background-only videos, lowering overall Avg from 64.1 to 62.7. The score $\tau$ does not remove these false alarms because it decides whether the retrieved target is active, not whether any event is present. Stage 4 is trained with oracle targets, and training it with retrieved, mixed, scheduled, or perturbed targets gives 60.8 to 63.6 Avg, below 64.1 (Appendix~\ref{app:retrieval}).

Adding 243 VGGSound classes absent from OV-AVEBench to the test vocabulary ($M$ from 68 to 311) lowers RIVEL from 64.1 to 54.3 Avg and the retrained fine-tuned ImageBind baseline from 57.0 to 45.0. RIVEL's drop comes mostly from retrieval, whose accuracy falls from 70.9\% to 58.9\%. With thresholds retuned on validation at each size, the baseline reaches only 47.2 at $M{=}311$, so threshold calibration alone does not explain RIVEL's advantage, which holds at every vocabulary size (Appendix~\ref{app:poolinv}).

\subsection{Selective Prediction}
\label{sec:selective}

\begin{figure}[t]
    \centering
    \includegraphics[width=\columnwidth]{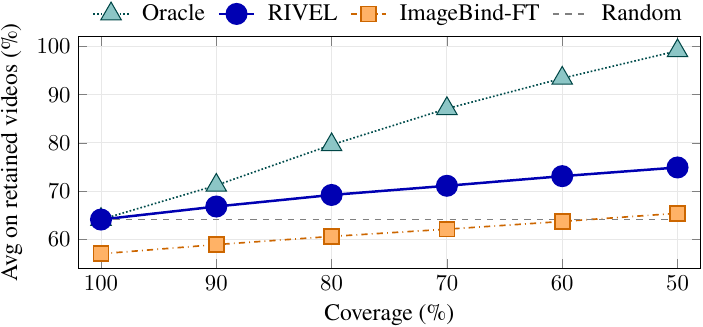}
    \caption{Selective performance on retained videos. RIVEL rises from $64.1$ at full coverage to $71.1$ at $70\%$ and $74.9$ at $50\%$ coverage. ImageBind-FT is the fine-tuned ImageBind baseline retrained with our pipeline and ranked with the same confidence score. The oracle ranks RIVEL's videos by realized per-video Avg against ground truth. Random abstention on RIVEL is the lower reference.}
    \label{fig:selective}
\end{figure}

Selective prediction trades coverage for performance~\citep{chow1970reject,geifman2017selective,geifman2019selectivenet}. At the video level, we rank videos by mean segment-level maximum softmax probability without additional training~\citep{hendrycks2017baseline}. Retained-video Avg rises from $64.1$ to $71.1 \pm 0.4$ at $70\%$ coverage and $74.9 \pm 0.1$ at $50\%$. Both exceed random abstention and remain below the three-seed oracle bound (Figure~\ref{fig:selective}). The same ranking raises the retrained fine-tuned ImageBind baseline by 5.1 points at $70\%$ coverage, so the gain is not specific to RIVEL, although RIVEL stays highest at every coverage level.

\section{Conclusion}
\label{sec:conclusion}

RIVEL localizes segments by contrasting a retrieved target with high-scoring alternatives. It reaches 64.1\% on OV-AVEBench, 6.3 points above the published fine-tuned ImageBind baseline, exceeds zero-shot audio-visual language models and AV$^2$A in overall Avg on this benchmark, and reaches $64.4 \pm 0.5\%$ in zero-shot AVE transfer. The role intervention shows that $\tau$ is sensitive to the target-rival assignment, and a nonlinear segment-wise control shows a small but consistent temporal benefit. Gap analysis implicates both retrieval and localization, and an oracle indicator of foreground presence, with calibration, raises retrieval accuracy to an upper bound of 89.1\%.

\paragraph{Limitations and future work.}
The main limitation of RIVEL is its dependence on video-level retrieval. Stage 4 cannot recover from a background target, and training it with retrieved or perturbed targets did not help. The effects of calibration and vocabulary growth also arise mainly in retrieval, and AV$^2$A with LLP-tuned thresholds remains stronger on AVE. RIVEL also assumes that test events belong to the candidate vocabulary. Future work should improve foreground-background detection and event-level localization, and make Stage 4 robust to imperfect targets.

\section*{Acknowledgments}
This work was supported by the National Research Foundation of Korea (NRF) grants funded by the Korean Government under Grants RS-2024-00422599 and RS-2026-25492338, and by the AI Seoul Tech Research Support Program of the Seoul Future Foundation.

\bibliography{references}

\clearpage
\appendix

\section{Implementation Details}
\label{app:impl}

Experiments run on one 48\,GB NVIDIA RTX A6000 GPU using Ubuntu 22.04, Python 3.11, PyTorch 2.0.1, and CUDA 11.7. We clip the global gradient norm to $0.8$. RIVEL has $4.52$M trainable parameters. Its $4.21$M-parameter temporal adapters use single-head self-attention with hidden and feed-forward dimensions of 256 and 512. The $0.20$M-parameter decoder uses width 128, dropout 0.1, two residual temporal convolutions with kernel size 3, and four-head self-attention.

For $m\in\{a,v\}$, let $P^m_{t,c}=\operatorname{softmax}_c(S^m_{t,c})$, with $\rho^m_t$ the top-1 probability and $\mu^m_t$ the top-1--top-2 probability margin. The proposal and verification inputs are
{\setlength{\jot}{5pt}
\begin{gather*}
\mathbf{x}^m_{t,c}
=[S^m_{t,c},P^m_{t,c},\rho^m_t,\mu^m_t,S^{\mathrm{fused}}_{t,c}]\in\mathbb{R}^{5},\\
\mathbf{x}^{av}_{t,c}
=\bigl[S^a_{t,c},S^v_{t,c},S^{\mathrm{fused}}_{t,c},|S^a_{t,c}-S^v_{t,c}|,\\
\operatorname{ReLU}(S^a_{t,c}S^v_{t,c}),
\tfrac{1}{2}(S^a_{t,c}+S^v_{t,c}),P^a_{t,c},P^v_{t,c}\bigr]\in\mathbb{R}^{8}.
\end{gather*}
}

Table~\ref{tab:loss} lists the weights of the loss terms in Eq.~\ref{eq:objective}. The state KL term supervises three states: target-active, rival-active, and background.

\begin{table}[!ht]
    \centering
    \small
    \setlength{\tabcolsep}{5pt}
    \begin{tabular}{@{}lc@{}}
        \toprule
        Loss & Weight \\
        \midrule
        Final-output CE & 1.0 \\
        Proposal-verification CE & 0.5 \\
        Retrieval CE & 1.0 \\
        Three-way state KL & 0.5 \\
        Target-rival BCE & 0.5 \\
        \bottomrule
    \end{tabular}
    \caption{Loss weights used for OV-AVEBench training.}
    \label{tab:loss}
\end{table}

\section{Decoder Input Ablation}
\label{app:decoder_ablation}

We retrain RIVEL with each evidence subset. Table~\ref{tab:feature_groups} shows that single-group inputs are weaker, whereas the two-group configurations approach the full input.

\noindent\begin{minipage}{\columnwidth}
Target only and rival only use just the audio, visual, fused, and PV logits of their group, so rival only receives no target values or target-rival differences. Rival only reaches 61.39, close to 61.66 for target only, and target $+$ rival reaches 63.36. In the other rows, the rival group includes the rival-minus-target PV difference (Table~\ref{tab:decoder_features}), so the groups overlap. Rival $+$ context reaches 63.97, within 0.13 points of the full input at 64.10. These rows therefore show that overlapping subsets recover most of the information in the full input, not that the groups are complementary sources.
\end{minipage}

\begin{table}[!ht]
    \centering
    \small
    \setlength{\tabcolsep}{4pt}
    \begin{tabular}{@{}lc<{\hphantom{\scriptsize$\pm$0.00}}c@{}}
        \toprule
        Decoder input & \pmhead{0.00}{Avg (\%)} & $\Delta$ Avg (pp) \\
        \midrule
        Target only & 61.66\rlap{\scriptsize$\pm$0.50} & $-2.44$ \\
        Rival only & 61.39\rlap{\scriptsize$\pm$0.82} & $-2.71$ \\
        Context only & 56.97\rlap{\scriptsize$\pm$3.17} & $-7.14$ \\
        Target $+$ rival & 63.36\rlap{\scriptsize$\pm$0.54} & $-0.74$ \\
        Target $+$ context & 63.86\rlap{\scriptsize$\pm$0.46} & $-0.24$ \\
        Rival $+$ context & 63.97\rlap{\scriptsize$\pm$0.60} & $-0.13$ \\
        Full input & \textbf{64.10}\rlap{\scriptsize$\pm$0.52} & $\phantom{-}0.00$ \\
        \bottomrule
    \end{tabular}
    \caption{Decoder evidence-group ablation on OV-AVEBench. Each configuration is retrained and averaged over three seeds. $\Delta$ Avg is measured from the full input in percentage points.}
    \label{tab:feature_groups}
\end{table}

\paragraph{Role-swap controls.}
The intervention of \S\ref{sec:intervention} moves the rival features to the target slots, moves the target features and the negated rival-minus-target difference to the rival slots, and exchanges the membership indicators. The other context features are unchanged. Table~\ref{tab:swap_controls} compares it with two controls.

\begin{table}[!ht]
    \centering
    \small
    \setlength{\tabcolsep}{4pt}
    \begin{tabular}{@{}l*{2}{c<{\hphantom{\scriptsize$\pm$00.0}}}@{}}
        \toprule
        Intervention & \pmhead{00.0}{$\tau$ sign flip} & \lastpmhead{00.0}{Label change} \\
        \midrule
        Full swap & 76.7\rlap{\scriptsize$\pm$4.4} & 64.3\rlap{\scriptsize$\pm$7.7} \\
        Swap, difference kept & 45.2\rlap{\scriptsize$\pm$16.8} & 38.3\rlap{\scriptsize$\pm$16.0} \\
        Difference negated only & \phantom{0}1.6\rlap{\scriptsize$\pm$1.2} & \phantom{0}3.3\rlap{\scriptsize$\pm$0.5} \\
        \bottomrule
    \end{tabular}
    \caption{Role-swap controls on foreground test segments (\%), as mean $\pm$ standard deviation over three seeds. ``Difference kept'' swaps everything except the rival-minus-target difference.}
    \label{tab:swap_controls}
\end{table}

\section{Robustness to Candidate-Pool Size}
\label{app:poolinv}

Figure~\ref{fig:motivation} compares softmax probability and the target-rival gap as the diagnostic pool grows. Let $M$ denote the number of candidate labels, including background. Each pool contains the target, background, and $M{-}2$ random non-target event classes. At $M=8$, we select each signal's threshold to maximize balanced foreground-background accuracy and then fix it. OV-AVEBench contains 67 event classes plus background, making $M=68$ the full test label space. These thresholds are diagnostic and affect neither training nor model selection.

Table~\ref{tab:poolinv} reports the signal means and AUC values across pool sizes. From $M=2$ to 68, the softmax foreground mean falls 15.5-fold, and the softmax AUC decreases by 0.018, compared with 0.006 for the gap. With the threshold fixed at $M=8$, the softmax balanced accuracy drops from 74.5\% at $M=8$ to 50.0\% at $M=68$, whereas the gap's balanced accuracy changes only from 75.1\% to 74.6\%. Over this range, both AUCs decrease by about 0.005, so the balanced-accuracy drop mainly reflects the fixed threshold. These results indicate greater pool-size robustness for the target-rival gap.

\begin{table}[!ht]
    \centering
    \small
    \setlength{\tabcolsep}{2.2pt}
    \begin{tabular}{@{}rcccc@{}}
        \toprule
        $M$ & Softmax mean & Gap mean & Softmax AUC & Gap AUC \\
        \midrule
        2   & 0.496 & $-0.017$ & 0.819 & 0.819 \\
        8   & 0.214 & $-0.020$ & 0.806 & 0.818 \\
        16  & 0.122 & $-0.023$ & 0.804 & 0.817 \\
        32  & 0.065 & $-0.029$ & 0.802 & 0.816 \\
        68  & 0.032 & $-0.041$ & 0.801 & 0.813 \\
        \bottomrule
    \end{tabular}
    \caption{Candidate-pool diagnostic on OV-AVEBench, averaged over five random pools. $M$ includes event labels and background. Means are computed on foreground segments. AUC measures foreground-background discrimination. Softmax uses target probability, while the gap subtracts the strongest non-target score from the target score.}
    \label{tab:poolinv}
\end{table}

\paragraph{End-to-end vocabulary expansion.}
We add 30 to 243 VGGSound~\citep{chen2020vggsound} classes absent from OV-AVEBench to the test vocabulary, so that $M$ grows from 68 to 311. Model weights, thresholds, and test videos are unchanged. ImageBind (FT) is the fine-tuned ImageBind baseline retrained with our pipeline (Stage~1 in Table~\ref{tab:component_ablation}), and PV is the proposal-verification readout of RIVEL.

\begin{table}[!ht]
    \centering
    \small
    \setlength{\tabcolsep}{4pt}
    \begin{tabular}{@{}rccccc@{}}
        \toprule
        $M$ & RIVEL & PV & IB (FT) & AV$^2$A (IB) & IB (TF) \\
        \midrule
        68  & \textbf{64.09} & \underline{57.19} & 57.03 & 54.40 & 46.61 \\
        98  & \textbf{62.30} & \underline{55.51} & 54.61 & 51.38 & 45.16 \\
        128 & \textbf{60.65} & \underline{54.08} & 52.74 & 49.33 & 44.20 \\
        188 & \textbf{58.31} & \underline{51.84} & 49.64 & 46.15 & 42.42 \\
        248 & \textbf{56.28} & \underline{49.93} & 47.22 & 43.51 & 40.36 \\
        311 & \textbf{54.29} & \underline{48.22} & 45.00 & 41.16 & 39.62 \\
        \midrule
        Drop & 9.80 & 8.97 & 12.03 & 13.24 & 6.99 \\
        Rel.\ drop (\%) & 15.3 & 15.7 & 21.1 & 24.3 & 15.0 \\
        \bottomrule
    \end{tabular}
    \caption{OV-AVEBench test Avg as VGGSound distractor classes are added to the vocabulary, averaged over three seeds and, for intermediate $M$, three random draws of added classes. The best and second-best values in each row are in bold and underlined. IB denotes ImageBind. Drop is the decrease from $M{=}68$ to $M{=}311$ in points, and Rel.\ drop divides it by the $M{=}68$ value.}
    \label{tab:vocab_sweep}
\end{table}

RIVEL remains highest at every size, and its margin over the fine-tuned baseline grows from 7.1 to 9.3 points. Retrieval accuracy falls from 70.9\% to 58.9\%, while Avg on correctly and incorrectly retrieved videos changes only from 84.7 to 83.4 and from 13.9 to 12.7. About 8.5 of the 9.8-point decrease therefore comes from retrieval. The training-free baseline decreases least because it predicts background more often as its audio and visual top-1 classes agree less.

\paragraph{Threshold retuning.}
We also retune a foreground-background threshold $\theta$ for each method at each vocabulary size. A segment is foreground if the score of the top event class exceeds $\theta$. The logit readout uses the event logit minus the background logit, and the softmax readout uses the event's softmax probability. We select $\theta$ by validation Avg with the same distractor classes.

\begin{table}[!ht]
    \centering
    \small
    \setlength{\tabcolsep}{3pt}
    \begin{tabular}{@{}llccccc@{}}
        \toprule
        & & \multicolumn{2}{c}{$M{=}68$} & \multicolumn{3}{c}{$M{=}311$} \\
        \cmidrule(lr){3-4}\cmidrule(l){5-7}
        Readout & Method & Argmax & Retuned & Argmax & Retuned & Fixed \\
        \midrule
        \multirow{3}{*}{Logit}
          & IB (FT) & 57.0 & 56.9 & 45.0 & 47.2 & 45.7 \\
          & PV      & 57.2 & 58.0 & 48.2 & 48.3 & 46.0 \\
          & RIVEL   & 64.1 & 64.2 & 54.3 & 55.9 & 54.8 \\
        \midrule
        \multirow{3}{*}{Softmax}
          & IB (FT) & -- & 56.7 & -- & 45.6 & 33.5 \\
          & PV      & -- & 58.0 & -- & 48.4 & 48.1 \\
          & RIVEL   & -- & 64.3 & -- & 56.0 & 56.0 \\
        \bottomrule
    \end{tabular}
    \caption{Test Avg with foreground-background thresholds retuned on validation at each vocabulary size, averaged over three seeds. Argmax uses no threshold. Retuned selects $\theta$ at the same $M$. Fixed applies the threshold selected at $M{=}68$ to $M{=}311$.}
    \label{tab:vocab_threshold}
\end{table}

Retuning recovers only 2.2 of the 12.0-point decrease of the fine-tuned baseline, and RIVEL without retuning remains above the best retuned baseline at both sizes. With the softmax readout, the threshold fixed at $M{=}68$ makes the fine-tuned baseline predict background for every segment, whereas PV and RIVEL stay within 0.4 and 0.1 points of their retuned results.

\FloatBarrier

\section{Seen-Unseen Statistical Equivalence}
\label{app:tost}

We use videos as the unit of analysis because segments within a video are correlated. Each correctly retrieved foreground video contributes the fraction of its foreground segments with $\tau>0$, and we compare the seen and unseen means with two one-sided Welch tests. Table~\ref{tab:tost_video} reports the per-seed results.

\begin{table}[!ht]
    \centering
    \small
    \setlength{\tabcolsep}{1.9pt}
    \begin{tabular}{@{}ccccc@{}}
        \toprule
        Seed & Seen ($n$) & Unseen ($n$) & Diff. [90\% CI] & $p_{\mathrm{TOST}}$ \\
        \midrule
        123 & 98.3 (1022) & 98.2 (2156) & $\phantom{-}0.02$ [$-0.49$, 0.53] & $7.7{\times}10^{-11}$ \\
        456 & 97.0 (1025) & 97.3 (2324) & $-0.37$ [$-1.05$, 0.32] & $4.7{\times}10^{-5}$ \\
        789 & 97.2 (1051) & 97.1 (2501) & $\phantom{-}0.11$ [$-0.56$, 0.78] & $1.7{\times}10^{-6}$ \\
        \bottomrule
    \end{tabular}
    \caption{Video-level TOST at the $\pm 2$ percentage-point margin. Parentheses give the number of correctly retrieved foreground videos. Differences and 90\% CIs are seen minus unseen. The $p_{\mathrm{TOST}}$ column reports the larger p-value from the two one-sided tests.}
    \label{tab:tost_video}
\end{table}

Across seeds, the mean seen-minus-unseen difference is $-0.08 \pm 0.21$ points. Per-video sign-based localization accuracy differs by $+2.32 \pm 0.53$ points and the class-level detection rate by $-0.53 \pm 0.39$ points, both equivalent at $\pm 5$ points in all seeds.

Table~\ref{tab:tost_margin} reports the video-level TOST p-values at each margin. These tests are not corrected for multiple comparisons.

\begin{table}[!ht]
    \centering
    \small
    \setlength{\tabcolsep}{4pt}
    \begin{tabular}{@{}ccccc@{}}
        \toprule
        Seed & $\pm 1$ & $\pm 2$ & $\pm 3$ & $\pm 5$ \\
        \midrule
        123 & $7.3{\times}10^{-4}$ & $7.7{\times}10^{-11}$ & $5.1{\times}10^{-22}$ & $7.9{\times}10^{-56}$ \\
        456 & $0.065$ & $4.7{\times}10^{-5}$ & $1.7{\times}10^{-10}$ & $4.7{\times}10^{-28}$ \\
        789 & $0.014$ & $1.7{\times}10^{-6}$ & $7.0{\times}10^{-13}$ & $1.2{\times}10^{-32}$ \\
        \bottomrule
    \end{tabular}
    \caption{Video-level TOST p-values for foreground true-positive rates at margins of $\pm 1$, $\pm 2$, $\pm 3$, and $\pm 5$ percentage points. Equivalence at level 0.05 fails only for seed 456 at $\pm 1$.}
    \label{tab:tost_margin}
\end{table}

\paragraph{Without conditioning on correct retrieval.}
Table~\ref{tab:tpr_ladder} removes the conditions of the main analysis one at a time. Over all event videos, the seen-unseen difference grows to about 10 points because retrieval fails more often for unseen classes and the true-positive rate is near zero after a retrieval failure. False-alarm rates on background segments of these videos are 36.3\% for seen and 37.2\% for unseen classes.

\begin{table}[!ht]
    \centering
    \small
    \setlength{\tabcolsep}{3pt}
    \begin{tabular}{@{}llccc@{}}
        \toprule
        Videos & Decision & Seen & Unseen & Diff. \\
        \midrule
        Correct retrieval & Sign of $\tau$ & 97.5 & 97.5 & \phantom{0}$-0.1$ \\
        Correct retrieval & Final & 93.4 & 91.7 & \phantom{0}$+1.7$ \\
        Incorrect retrieval & Final & \phantom{0}3.6 & \phantom{0}1.7 & \phantom{0}$+1.8$ \\
        All event videos & Sign of $\tau$ & 80.8 & 71.6 & \phantom{0}$+9.1$ \\
        All event videos & Final & 78.0 & 67.8 & $+10.2$ \\
        \midrule
        \multicolumn{2}{@{}l}{Retrieval error rate} & 17.1 & 26.6 & \\
        \bottomrule
    \end{tabular}
    \caption{Mean per-video foreground true-positive rate (\%) on event videos, averaged over three seeds. Final denotes the final prediction of RIVEL, which is correct on a foreground segment when it predicts the true class.}
    \label{tab:tpr_ladder}
\end{table}

\section{Cross-Dataset Transfer to AVE}
\label{app:ave}

AVE~\citep{tian2018ave} contains 28 classes, with 3{,}339 training, 402 validation, and 402 test videos. Table~\ref{tab:ave_results} reports zero-shot transfer accuracy with the backbone and tuning data of each method. AV$^2$A$^\dagger$ rows are our runs of its official code on ImageBind features, and the same code reproduces its CLIP\&CLAP result on AVE (68.8\% versus 68.5\%).

\begin{table}[!ht]
    \centering
    \small
    \setlength{\tabcolsep}{3pt}
    \begin{tabular}{@{}lllc<{\hphantom{\scriptsize$\pm$0.0}}@{}}
        \toprule
        Method & Backbone & Tuned on & \lastpmhead{0.0}{Acc (\%)} \\
        \midrule
        ImageBind (TF) & ImageBind & -- & 54.8 \\
        ImageBind (FT) & ImageBind & OV-AVEBench & 61.9 \\
        RIVEL & ImageBind & OV-AVEBench & 64.4\rlap{\scriptsize$\pm$0.5} \\
        \quad no BG retrieval & ImageBind & OV-AVEBench & 72.2\rlap{\scriptsize$\pm$0.9} \\
        AV$^2$A$^\dagger$ & ImageBind & OV-AVEBench & 57.7 \\
        \midrule
        AV$^2$A & CLIP\&CLAP & LLP & 68.5 \\
        AV$^2$A & LanguageBind & LLP & \textbf{72.8} \\
        AV$^2$A$^\dagger$ & ImageBind & LLP & \underline{72.4} \\
        \bottomrule
    \end{tabular}
    \caption{Zero-shot transfer accuracy on AVE. ImageBind (TF) and (FT) are from \citet{zhou2024ovave}, and AV$^2$A rows without $\dagger$ are from \citet{shaar2025av2a}. RIVEL is mean~$\pm$ standard deviation over three seeds. ``No BG retrieval'' excludes background from video-level retrieval. The best and second-best accuracies are in bold and underlined.}
    \label{tab:ave_results}
\end{table}

\paragraph{Tuning data.}
Table~\ref{tab:ave_2x2} crosses the optimization data with the evaluation dataset. RIVEL optimized on AVE is trained on the AVE training split with the same settings. AV$^2$A searches 202 hyperparameter configurations on the validation split of each dataset or uses its LLP-selected values. When both methods are optimized on the same data, RIVEL is higher in three of the four cells.

\begin{table}[!ht]
    \centering
    \small
    \setlength{\tabcolsep}{4pt}
    \begin{tabular}{@{}llcc@{}}
        \toprule
        Optimized on & Method & OV-AVEBench Avg & AVE Acc \\
        \midrule
        \multirow{2}{*}{OV-AVEBench} & RIVEL & \textbf{64.1} & \textbf{64.4} \\
                                     & AV$^2$A & 54.4 & 57.7 \\
        \midrule
        \multirow{2}{*}{AVE} & RIVEL & 47.2 & \textbf{79.8} \\
                             & AV$^2$A & \textbf{48.0} & 71.8 \\
        \midrule
        LLP & AV$^2$A & 48.8 & 72.4 \\
        \bottomrule
    \end{tabular}
    \caption{Optimization data versus evaluation data, with all methods on ImageBind features. Bold marks the better method within each optimization setting. RIVEL rows average three seeds.}
    \label{tab:ave_2x2}
\end{table}

\paragraph{Background prior.}
AVE has no background-only videos, yet RIVEL trained on OV-AVEBench retrieves background for 24.9\% of AVE test videos. Excluding background from video-level retrieval raises AVE accuracy to $72.2 \pm 0.9\%$ but lowers OV-AVEBench Avg to 59.8. RIVEL and AV$^2$A optimized on AVE score below 8 Avg on OV-AVEBench background-only videos.

\begin{table}[!ht]
    \centering
    \small
    \setlength{\tabcolsep}{4pt}
    \begin{tabular}{@{}lccc<{\hphantom{\scriptsize$\pm$0.0}}@{}}
        \toprule
        AVE classes & Classes & Videos & \lastpmhead{0.0}{Acc (\%)} \\
        \midrule
        All & 28 & 402 & 64.4\rlap{\scriptsize$\pm$0.5} \\
        Overlap seen classes & \phantom{0}9 & 134 & 61.9\rlap{\scriptsize$\pm$1.7} \\
        Overlap unseen classes only & \phantom{0}6 & \phantom{0}91 & 63.4\rlap{\scriptsize$\pm$2.5} \\
        Absent from OV-AVEBench & 13 & 177 & 67.0\rlap{\scriptsize$\pm$1.7} \\
        \bottomrule
    \end{tabular}
    \caption{Zero-shot AVE accuracy of RIVEL by overlap with OV-AVEBench classes, as mean $\pm$ standard deviation over three seeds.}
    \label{tab:ave_overlap}
\end{table}

\paragraph{Class overlap.}
Table~\ref{tab:ave_overlap} groups AVE classes by their overlap with OV-AVEBench, counting partial matches such as cat and cat purring as overlapping. Accuracy is highest on classes absent from OV-AVEBench.

\FloatBarrier

\section{Additional Study on UnAV-100}
\label{app:unav100}

\begin{figure*}[t]
    \centering
    \includegraphics[width=\textwidth]{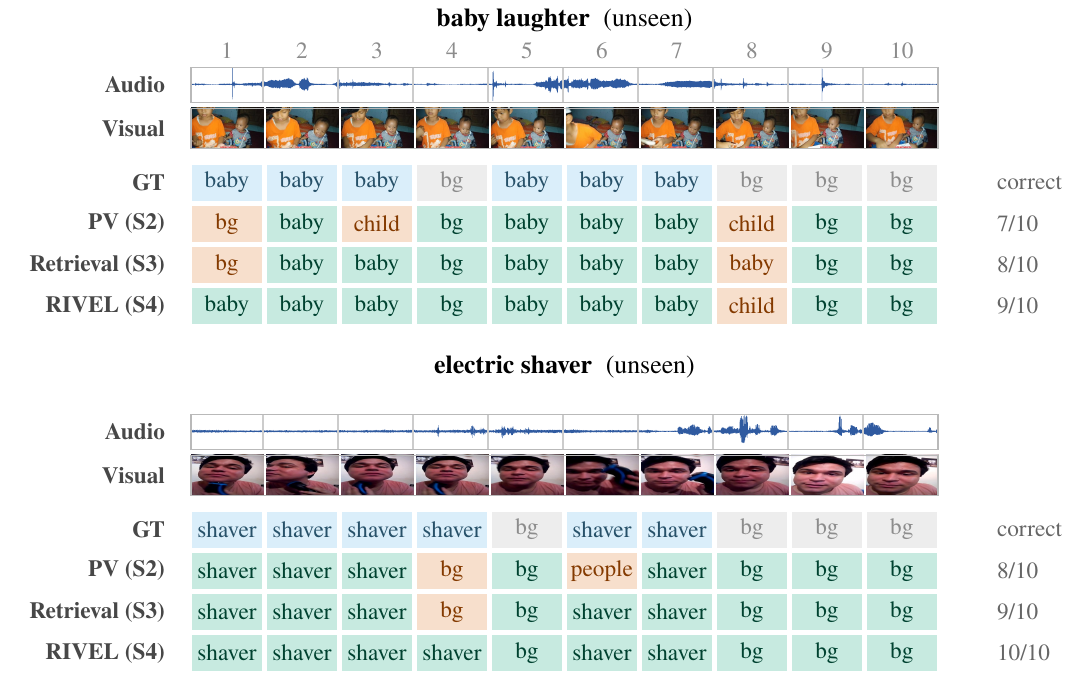}
    \caption{Per-segment predictions from the full RIVEL model for two unseen-class OV-AVEBench test clips with non-contiguous events. For readability, ``baby'' and ``shaver'' abbreviate ``baby laughter'' and ``electric shaver.'' The cumulative stages improve accuracy from $7$ to $9$ and from $8$ to $10$ correct segments, respectively.}
    \label{fig:progression}
\end{figure*}

We use UnAV-100~\citep{geng2023unav} to test whether localization and retrieval gaps also appear with dense multi-label events in untrimmed videos. This study uses different splits and metrics from OV-DAVEL~\citep{yu2025ovdavel} and therefore does not provide a direct comparison.

For each of two seen/unseen ratios ($75/25$ and $50/50$), we draw ten random class splits, train on seen classes, and evaluate each class against background rather than event-class rivals, with the full 101-class vocabulary including background. We select checkpoints by seen-class Seg-F1 and report metrics on the full validation set.

We evaluate localization conditioned on the ground-truth event class using segment-level F1 and detection mAP averaged over tIoU thresholds from 0.1 to 0.9. We evaluate retrieval with Recall@5. End-to-end mAP includes both stages. Table~\ref{tab:unav100} summarizes the results. U/S denotes the unseen-to-seen performance ratio.

\begin{table}[!ht]
    \centering
    \small
    \setlength{\tabcolsep}{7pt}
    \begin{tabular}{@{}ll*{2}{c<{\hphantom{\scriptsize$\pm$0.0}}}c@{}}
        \toprule
        Split & Metric & \pmhead{0.0}{Seen} & \pmhead{0.0}{Unseen} & U/S \\
        \midrule
        \multirow{4}{*}{$75/25$}
          & Loc. Seg-F1 & 76.3\rlap{\scriptsize$\pm$2.2} & 65.6\rlap{\scriptsize$\pm$3.9} & $86\%$ \\
          & Loc. mAP    & 32.3\rlap{\scriptsize$\pm$1.6} & 26.5\rlap{\scriptsize$\pm$2.7} & $82\%$ \\
          & Retr. R@5   & 82.0\rlap{\scriptsize$\pm$3.4} & 65.7\rlap{\scriptsize$\pm$7.5} & $80\%$ \\
          & E2E mAP     & 28.8\rlap{\scriptsize$\pm$1.3} & 21.9\rlap{\scriptsize$\pm$2.2} & $76\%$ \\
        \midrule
        \multirow{4}{*}{$50/50$}
          & Loc. Seg-F1 & 75.0\rlap{\scriptsize$\pm$3.8} & 66.1\rlap{\scriptsize$\pm$3.5} & $88\%$ \\
          & Loc. mAP    & 31.9\rlap{\scriptsize$\pm$3.4} & 25.4\rlap{\scriptsize$\pm$3.6} & $80\%$ \\
          & Retr. R@5   & 73.0\rlap{\scriptsize$\pm$6.1} & 63.5\rlap{\scriptsize$\pm$5.1} & $87\%$ \\
          & E2E mAP     & 27.9\rlap{\scriptsize$\pm$2.7} & 21.2\rlap{\scriptsize$\pm$3.0} & $76\%$ \\
        \bottomrule
    \end{tabular}
    \caption{UnAV-100 results reported as mean $\pm$ standard deviation over ten random class splits. Seg-F1 and R@5 are percentages, and mAP is averaged over tIoU thresholds from 0.1 to 0.9.}
    \label{tab:unav100}
\end{table}

Table~\ref{tab:unav100} shows that unseen localization retains $80$--$88\%$ of seen performance, retrieval retains $80$--$87\%$, and end-to-end mAP retains $76\%$, so both stages show seen-unseen gaps.

\section{Qualitative Results}
\label{app:qualitative}

Figure~\ref{fig:progression} shows two unseen-class videos whose foreground intervals are separated by background. The Stage 3 readout corrects one segment in each clip, and Stage 4 recovers one more, reaching 9/10 and 10/10 correct segments. The remaining ``child'' prediction is a false positive on a background segment.

\section{Comparison with Audio-Visual Language Models and AV$^2$A}
\label{app:mllm}

\paragraph{Protocol.}
We follow the Video-LLaMA2~\citep{videollama2} protocol of OV-AVEBench~\citep{zhou2024ovave}. Each model receives the ten frames sampled at 1\,fps, the 10-second audio track, and the 67 test class names plus ``none,'' and answers with one class name and a start and end second. We map each answer to the nearest candidate name, convert the interval to segment labels, and evaluate it with the same code as RIVEL. Qwen2.5-Omni-7B~\citep{xu2025qwen25omni} runs in bfloat16, and Qwen3-Omni-30B-A3B~\citep{xu2025qwen3omni} runs with its language model in 4-bit NF4 quantization, both with greedy decoding. Gemini 2.5 was no longer offered to new API projects, so we use Gemini 3 Flash~\citep{google2025gemini3flash} with temperature 0. All models run zero-shot.

\paragraph{AV$^2$A.}
With its official code, AV$^2$A~\citep{shaar2025av2a} reaches 46.9 Avg on OV-AVEBench with its CLIP\&CLAP backbone and LLP-selected hyperparameters, and 54.4 on ImageBind features with 202 configurations searched on OV-AVEBench validation.

\begin{table}[!ht]
    \centering
    \small
    \setlength{\tabcolsep}{2.5pt}
    \begin{tabular}{@{}lccccc@{}}
        \toprule
        Subset & Videos & RIVEL & Q2.5-O & Q3-O & Gemini \\
        \midrule
        All & 5{,}820 & \textbf{64.1} & 54.0 & 54.1 & \underline{59.8} \\
        Seen events & 1{,}246 & \textbf{73.7} & 59.2 & 66.1 & \underline{68.4} \\
        Unseen events & 3{,}168 & 62.0 & 67.2 & \underline{71.0} & \textbf{74.6} \\
        \quad 1--6\,s & \phantom{0,}782 & \textbf{54.2} & 35.5 & 39.9 & \underline{53.2} \\
        \quad 7--9\,s & \phantom{0,}636 & 52.1 & 48.7 & \underline{52.6} & \textbf{57.7} \\
        \quad 10\,s & 1{,}750 & 69.1 & 88.2 & \textbf{91.7} & \underline{90.3} \\
        All events, 1--6\,s & 1{,}091 & \textbf{56.5} & 34.5 & 38.2 & \underline{51.6} \\
        Background-only & 1{,}406 & \textbf{60.2} & \underline{19.5} & 5.4 & 18.9 \\
        \midrule
        Class acc., seen & & 82.9 & 79.0 & \textbf{84.8} & \underline{84.3} \\
        Class acc., unseen & & 73.5 & 90.6 & \underline{92.5} & \textbf{93.3} \\
        ``None'' answers & & -- & 1.6 & 0.3 & 2.6 \\
        \bottomrule
    \end{tabular}
    \caption{OV-AVEBench test Avg by subset. Unlike Table~\ref{tab:main_results}, the seen and unseen rows contain only event videos. Event lengths count audio-visual segments. Q2.5-O, Q3-O, and Gemini denote Qwen2.5-Omni, Qwen3-Omni, and Gemini 3 Flash. Class accuracy is computed over event videos and ``None'' answers over all videos. The best and second-best values in each row are in bold and underlined. RIVEL is averaged over three seeds.}
    \label{tab:mllm_subsets}
\end{table}

\paragraph{Results.}
The language models recognize unseen classes more accurately (Table~\ref{tab:mllm_subsets}). They also answer with the full clip for 72\% to 85\% of event videos, which is often correct because 55\% of unseen event videos span all ten segments. On unseen events of at most six seconds, RIVEL scores 54.2, compared with 53.2 for Gemini 3 Flash and below 40 for the Qwen models. The language models rarely answer ``none'' and score at most 19.5 on background-only videos.

\paragraph{Runtime.}
On one RTX A6000 with batch size 1, RIVEL takes 0.40\,s per video including ImageBind feature extraction, compared with 2.08\,s for Qwen2.5-Omni and about 4.4\,s for Qwen3-Omni.

\section{Retrieval Outcomes and Target Conditioning}
\label{app:retrieval}

Table~\ref{tab:retrieval_outcomes} splits the test videos by RIVEL's retrieval outcome. RIVEL's gain over the PV readout comes from correctly retrieved event videos. When the retrieved event class is wrong, $\tau$ supports it and RIVEL falls below the PV readout.

\begin{table}[!ht]
    \centering
    \small
    \setlength{\tabcolsep}{3pt}
    \begin{tabular}{@{}lcccc@{}}
        \toprule
        Videos, retrieved target & Share & RIVEL & PV & Oracle \\
        \midrule
        Event, correct & 57.7 & 81.8 & 65.7 & 81.8 \\
        Event, other event & \phantom{0}8.2 & \phantom{0}7.6 & 13.9 & 53.2 \\
        Event, background & \phantom{0}9.9 & 17.1 & 17.1 & 56.5 \\
        Background-only, correct & 13.2 & 97.4 & 97.4 & 97.4 \\
        Background-only, event & 11.0 & 15.6 & 32.9 & 32.9 \\
        \midrule
        All & 100.0 & 64.1 & 57.2 & 73.7 \\
        \bottomrule
    \end{tabular}
    \caption{Test Avg by retrieval outcome, averaged over three seeds. Share is the percentage of test videos. PV is the proposal-verification readout of the same checkpoint ($\tau{=}0$). Oracle gives RIVEL the ground-truth target, which is background for background-only videos.}
    \label{tab:retrieval_outcomes}
\end{table}

\paragraph{Calibration.}
Table~\ref{tab:decomp} calibrates retrieval scores as $g'(c)=g(c)-\beta\bar g(c)$, where $\bar g(c)$ is the mean score of event class $c$ over validation videos~\citep{zhou2023distnorm}, and leaves the background score unchanged. Validation accuracy on event videos selects $\beta=0.5$ from $\{0.0,0.1,\ldots,1.0\}$. No test data or retraining is used.

\paragraph{Training with non-oracle targets.}
Stage~4 is trained with oracle targets and tested with retrieved ones. On validation, oracle targets give $73.6 \pm 0.8$ Avg and retrieved targets $63.7 \pm 0.7$. We retrain Stage~4 with the retrieved target for every video (Retrieved), with probability 0.5 per video (Mixed), with a probability rising linearly from 0 to 1 over training (Scheduled), or with a random wrong target with probability 0.2 (Perturbed). The state and target-rival losses treat all segments of a wrong training target as inactive. No schedule exceeds oracle-target training (Table~\ref{tab:target_training}).

\medskip\noindent\begin{minipage}{\columnwidth}
    \centering
    \small
    \setlength{\tabcolsep}{4pt}
    \begin{tabular}{@{}lcc@{}}
        \toprule
        & \multicolumn{2}{c}{Test target} \\
        \cmidrule(l){2-3}
        Training target & Retrieved & Oracle \\
        \midrule
        Oracle (RIVEL) & \textbf{64.1} & \textbf{73.7} \\
        Retrieved & 60.8 & 59.7 \\
        Mixed ($p{=}0.5$) & 63.1 & 70.5 \\
        Scheduled ($p$: $0 \to 1$) & 62.8 & 69.6 \\
        Perturbed ($q{=}0.2$) & \underline{63.6} & \underline{70.8} \\
        \bottomrule
    \end{tabular}
    \captionof{table}{Test Avg of Stage~4 trained with different targets, averaged over three seeds. The best and second-best values in each column are in bold and underlined. Retrieved test targets give the end-to-end result.}
    \label{tab:target_training}
\end{minipage}

\end{document}